\documentclass[letterpaper]{article} 
\usepackage{aaai2027}  
\usepackage[hyphens]{url}  
\usepackage{graphicx} 
\usepackage{natbib}  
\usepackage{caption} 
\usepackage{algorithm}
\usepackage{algorithmic}

\usepackage{newfloat}
\usepackage{listings}
\DeclareCaptionStyle{ruled}{labelfont=normalfont,labelsep=colon,strut=off} 
\floatstyle{ruled}
\newfloat{listing}{tb}{lst}{}
\floatname{listing}{Listing}

\usepackage{booktabs,array}
\usepackage{amsmath}

\title{Decoupling Spatial Memory in Navigation World Models}
\author{
    Wangtian Shen\textsuperscript{\rm 1},
    Mingkun Zhang\textsuperscript{\rm 1},
    Zihao Pei\textsuperscript{\rm 1},
    Haijian Qin\textsuperscript{\rm 2},
    Ziyang Meng\textsuperscript{\rm 1}\corresponding,
    Wei Min\textsuperscript{\rm 3}
}
\affiliations{
    \textsuperscript{\rm 1}State Key Laboratory of Precision Measurement Technology and Instruments,\\
    Department of Precision Instrument, Tsinghua University\\
    \textsuperscript{\rm 2}Beijing Information Science and Technology University\\
    \textsuperscript{\rm 3}Shadow AI\\
    swt22@mails.tsinghua.edu.cn, zhangmk24@mails.tsinghua.edu.cn, peizh24@mails.tsinghua.edu.cn,\\
    2023030035@bistu.edu.cn, ziyangmeng@tsinghua.edu.cn, minwei@yingshen-ai.com
}

\begin{document}

\maketitle

\begin{abstract}
Navigation world models predict future observations from the current observation and action, enabling agents to anticipate visual consequences before acting. Although they often perform well in familiar environments, they generalize poorly to unseen scenes. We trace this failure to \emph{spatial memory shortcut learning}: instead of acquiring transferable predictive knowledge about action-conditioned dynamics, a model may localize the current observation and retrieve future views from scene-specific spatial-memory knowledge memorized during training. We substantiate this shortcut through a theoretical decomposition of next-observation prediction and pose-probe experiments showing that absolute pose is recoverable from frozen intermediate features. To mitigate this shortcut, we propose Decoupling Spatial Memory in Navigation World Models (DS-NWM), which adopts a pose probe and adversarial learning to suppress scene-specific spatial-memory knowledge in the shared predictive backbone, decoupling it from transferable predictive knowledge. Experiments show that DS-NWM improves unseen-scene prediction across multiple horizons, mitigates shortcut learning in intermediate representations, and provides a better pretrained model for finetuning on new environments. As an extension, we also study seen-scene prediction with scene-specific memory blocks, showing that scene-specific spatial-memory knowledge can be useful when kept separate from the shared backbone.
\end{abstract}

\begin{links}
    \link{Code}{https://github.com/robotnav-bot/DS-NWM}
\end{links}

\section{Introduction}

World models play an important role in visual navigation by predicting how future observations will evolve under an agent's actions. These predictions allow an agent to anticipate possible outcomes before acting and provide a useful basis for planning and decision making. However, existing navigation world models that perform well in seen scenes often suffer a substantial performance drop in unseen scenes, suggesting that, alongside transferable predictive knowledge, their learned representations also encode scene-specific spatial-memory knowledge.

\begin{figure*}[t]
    \centering
    \includegraphics[width=0.85\linewidth]{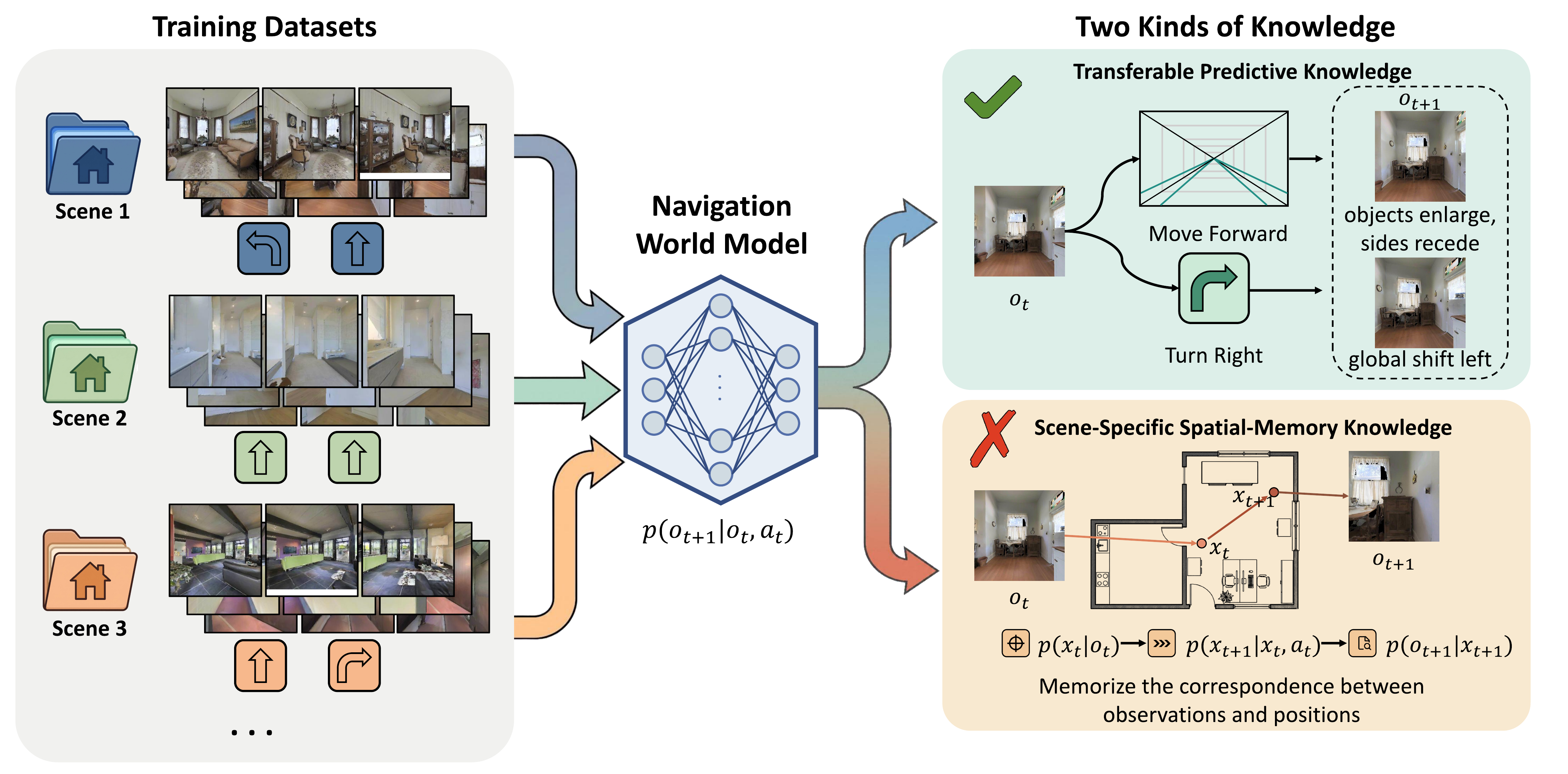}
    \caption{Navigation world models can learn both transferable predictive knowledge and scene-specific spatial-memory knowledge. When these forms of knowledge are entangled, the model may rely on a localize-then-retrieve shortcut that transfers poorly to unseen scenes.}
    \label{fig:intro_overview}
\end{figure*}

We hypothesize that navigation world-model training produces two intertwined forms of knowledge. The first is \emph{transferable predictive knowledge} about action-conditioned visual dynamics, such as objects becoming larger during forward motion or the view shifting during a turn. The second is \emph{scene-specific spatial-memory knowledge}: knowledge that particular objects or visual structures appear at specific locations within a given scene. Scene-specific spatial-memory knowledge can be useful in familiar scenes, but when it becomes entangled with transferable predictive knowledge in the shared representation, it may encourage a \emph{localize-then-retrieve} shortcut: infer the current pose from the image, advance the pose according to the action, and recover the next view from memorized scene structure. This shortcut can reduce training error while offering limited benefit in a previously unseen environment. Figure~\ref{fig:intro_overview} illustrates these two forms of knowledge and their different roles in prediction.

Our probing analysis shows that absolute pose can be recovered from the intermediate representations of a pretrained navigation world model, indicating that its features retain scene-specific spatial-memory knowledge. Motivated by this observation, we propose \textbf{D}ecoupling \textbf{S}patial Memory in \textbf{N}avigation \textbf{W}orld \textbf{M}odels (DS-NWM), a framework that suppresses shortcut-learned spatial-memory knowledge in the shared predictive backbone. DS-NWM attaches a pose probe to intermediate world-model features and places a gradient reversal layer (GRL) before the probe, so the probe learns to recover absolute pose while the backbone learns to make pose-related information less recoverable. This adversarial objective encourages the shared backbone to rely less on scene-specific spatial-memory knowledge and more on transferable predictive knowledge.

Experiments show that DS-NWM improves unseen-scene prediction across horizons, reduces recoverable pose information in intermediate features, and provides a better pretrained model for finetuning on new environments. We also study seen-scene prediction with scene-specific memory blocks, showing that scene-specific spatial-memory knowledge remains useful when stored separately from the shared backbone. Overall, our results suggest that scene-specific spatial-memory knowledge is not inherently harmful; the key is to prevent it from being entangled with transferable predictive knowledge in the shared representation.

\section{Related Works}

World models learn action-conditioned dynamics to predict future states or observations, enabling agents to evaluate possible outcomes before acting. Early approaches learn compact latent dynamics for planning \citep{hafner2019learning}, while Dreamer-style methods use imagined rollouts to train policies \citep{hafner2020dreamer,hafner2025mastering}. In the context of visual navigation, PathDreamer predicts future panoramic observations \citep{koh2021pathdreamer}, while Navigation World Models (NWM) and DINO-WM combine world-model predictions with Cross-Entropy Method (CEM) planning, using predicted future visual representations to score and select candidate action sequences \citep{bar2025navigation,zhou2025dinowm}. In particular, DINO-WM predicts pretrained DINOv2 patch features rather than pixels, using them as reusable visual priors for zero-shot planning \citep{zhou2025dinowm}. Recent navigation world models improve inference efficiency through one-step generation or preserve structural details by modeling dynamics in dense visual representation spaces \citep{shen2026efficient,zhang2026rae}. Recent embodied and video world models use explicit external spatial memory, such as persistent 3D maps or geometry-grounded spatial memories, to improve long-horizon consistency \citep{zhou2025learning3d,wu2025longterm}. Unlike these methods, we study scene-specific spatial memory that may emerge within navigation world models and affect unseen-scene generalization.

Shortcut-learning research shows that models may rely on easily exploitable correlations in the training data instead of learning generalizable knowledge, resulting in strong training-distribution performance but poor transfer when conditions change \citep{geirhos2020shortcut}. Representation-learning methods provide tools for managing such environment-specific knowledge. In particular, Domain Separation Networks explicitly divide representations into shared and domain-private components \citep{bousmalis2016domain}, and domain-adversarial learning uses a gradient reversal layer to make shared features less predictive of domain-specific information \citep{ganin2016domain}. Meanwhile, visual predictive-coding training has been shown to induce internal cognitive maps, or spatial-memory-like representations, within the learned network \citep{gornet2024automated}. However, prior work has not examined how such internally learned spatial representations affect the prediction behavior and cross-scene generalization of navigation world models. We therefore test how adversarial pose supervision affects both position decoding and unseen-scene prediction.

\section{Methods}

\subsection{Formalizing Spatial Memory Shortcuts in Navigation World Models}

A navigation world model predicts the next observation $o_{t+1}$ given the current observation $o_t$ and action $a_t$. Consider a trajectory in a fixed static scene, and let $x_t$ denote the agent's pose in that scene's coordinate frame. Applying the chain rule gives
\begin{flalign}
    &p(o_{t+1} \mid o_t, a_t)&&\notag\\
    &= \iint p(o_{t+1}, x_{t+1}, x_t \mid o_t, a_t)
    \, dx_{t+1} \, dx_t&&\notag\\
    &= \iint p(o_{t+1} \mid x_{t+1}, x_t, o_t, a_t) \cdot p(x_{t+1} \mid x_t, o_t, a_t)&&\notag\\
    &\quad {}\cdot p(x_t \mid o_t, a_t)
    \, dx_{t+1} \, dx_t.&&
    \label{eq:shortcut_derivation}
\end{flalign}
We make three conditional independence assumptions. First, with the scene and its appearance fixed, we assume that the distribution of the next view depends only on the future pose:
\begin{equation}
    p(o_{t+1} \mid x_{t+1}, x_t, o_t, a_t)
    = p(o_{t+1} \mid x_{t+1}).
    \label{eq:render_assumption}
\end{equation}
Second, within a given scene, we assume that the pose transition depends only on the current pose and action:
\begin{equation}
    p(x_{t+1} \mid x_t, o_t, a_t)
    = p(x_{t+1} \mid x_t, a_t).
    \label{eq:dynamics_assumption}
\end{equation}
Third, given the current observation, we assume that the action provides no further information about the current pose:
\begin{equation}
    p(x_t \mid o_t, a_t)
    = p(x_t \mid o_t).
    \label{eq:localization_assumption}
\end{equation}

Substituting Equations~\eqref{eq:render_assumption}--\eqref{eq:localization_assumption} into Equation~\eqref{eq:shortcut_derivation} yields
\begin{flalign}
    &p(o_{t+1} \mid o_t, a_t)
    &&\notag\\
    &= \iint p(o_{t+1} \mid x_{t+1})
    \cdot p(x_{t+1} \mid x_t, a_t)&&\notag\\
    &\qquad \cdot p(x_t \mid o_t)
    \, dx_{t+1} \, dx_t. &&
    \label{eq:shortcut}
\end{flalign}
The scene is implicit in Equations~\eqref{eq:shortcut_derivation}--\eqref{eq:shortcut}. Across scenes, we identify an absolute pose by the pair $(e,x_t)$: the scene index $e$ specifies the coordinate frame, and $x_t$ gives the pose within that frame. The same coordinates can therefore refer to different places. In our probe, one head predicts the scene index and the other regresses the two-dimensional position within the scene.

Equation~\eqref{eq:shortcut} describes a possible \emph{localize-then-retrieve} shortcut. A model that recognizes a familiar scene could localize the current view, infer the next pose from the action, and retrieve a view using memorized scene structure. The decomposition motivates testing whether position is accessible in the model's features.

\subsection{Empirical Evidence of Spatial Memory in Intermediate Features}

We first test whether a probe can decode absolute position from a pretrained navigation world model. We pretrain an NWM following the architecture introduced in ~\citep{bar2025navigation}. Note that during pretraining, the model receives only the current observation $o_t$ and the relative action $a_t$ for each sample and absolute poses are never provided as inputs or prediction targets.

\begin{figure}[t]
    \centering
    \includegraphics[width=0.85\linewidth]{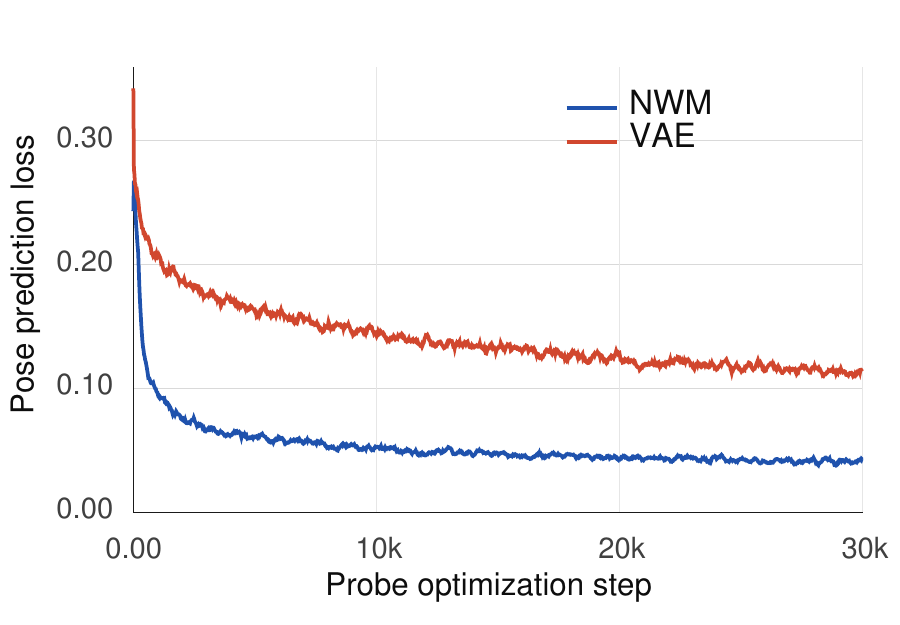}
    \caption{Training curves of the same two-layer MLP pose probe on frozen NWM and VAE features. Faster convergence and lower loss on NWM features indicate more readily recoverable absolute position.}
    \label{fig:pose_probe_loss}
\end{figure}

After pretraining, we freeze the NWM backbone and extract its intermediate features. We then train a two-layer MLP pose probe on top of these frozen features to regress the absolute pose associated with each observation. For Figures~\ref{fig:pose_probe_loss}, \ref{fig:pose_probe_spatial_pairwise}, and~\ref{fig:pose_probe_diag_loss}, we extract NWM or DS-NWM features from clean target images at the $\tau=1$ endpoint of the flow path.
As a scene-agnostic control, we apply the same two-layer pose probe and supervision protocol to features extracted from a separately trained VAE~\citep{blattmann2023stable}. As shown in Figure~\ref{fig:pose_probe_loss}, the probe trained on frozen NWM features converges substantially faster and reaches a lower pose-prediction loss than the probe trained on VAE features. Although the NWM is trained without explicit absolute-coordinate supervision and observes only relative actions, its intermediate features still allow the probe to recover absolute positions with substantially higher accuracy. This result establishes that the probe can access location cues in these features. Whether the model uses them to retrieve a future view remains an open question.

\subsection{DS-NWM Framework}
\begin{figure}[t]
    \centering
    \includegraphics[width=1\linewidth]{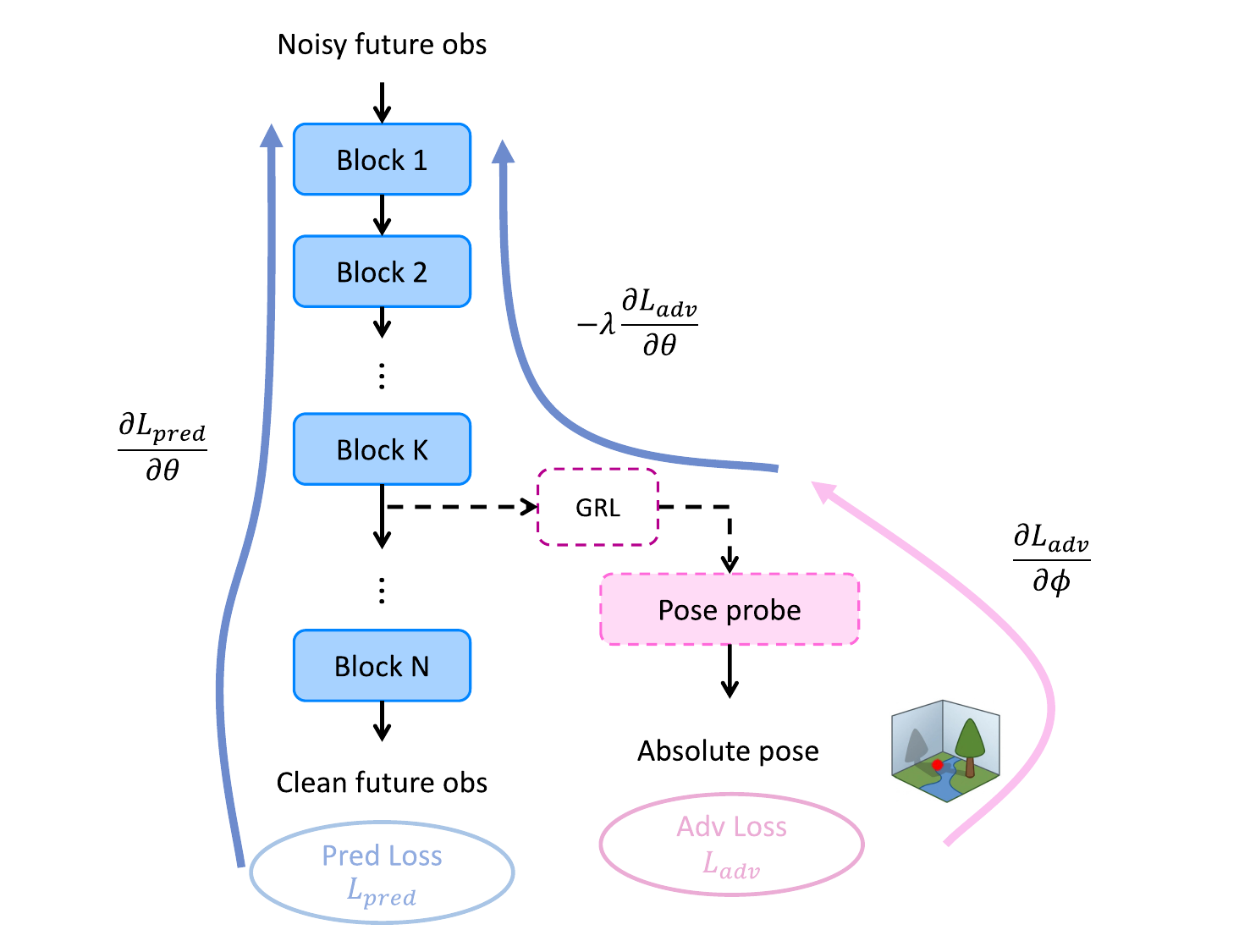}
    \caption{DS-NWM pipeline. An intermediate feature passes through a GRL to a shared pose probe, enabling adversarial suppression of recoverable pose information while preserving predictive knowledge.}
    \label{fig:method}
\end{figure}

DS-NWM attaches an adversarial pose probe to a selected intermediate backbone block (Figure~\ref{fig:method}). The prediction loss trains the backbone to model action-conditioned visual changes, while the adversarial objective discourages features that the probe can use to identify the scene and regress absolute position.

\begin{table*}[t]
    \centering
    {
    \small
    \setlength{\tabcolsep}{2.5pt}
    \begin{tabular}{@{}l*{12}{c}@{}}
        \toprule
        Method & \multicolumn{3}{c}{DINO $\downarrow$} & \multicolumn{3}{c}{DreamSim $\downarrow$} & \multicolumn{3}{c}{FID $\downarrow$} & \multicolumn{3}{c}{LPIPS $\downarrow$} \\
        \cmidrule(lr){2-4} \cmidrule(lr){5-7} \cmidrule(lr){8-10} \cmidrule(lr){11-13}
         & 1s & 2s & 4s & 1s & 2s & 4s & 1s & 2s & 4s & 1s & 2s & 4s \\
        \midrule
        NWM & 0.205 & 0.262 & 0.338 & 0.188 & 0.232 & 0.297 & 27.06 & 35.54 & 48.34 & 0.206 & 0.270 & 0.361 \\
        DS-NWM & \textbf{0.188} & \textbf{0.245} & \textbf{0.322} & \textbf{0.175} & \textbf{0.220} & \textbf{0.284} & \textbf{23.51} & \textbf{31.96} & \textbf{43.99} & \textbf{0.198} & \textbf{0.266} & \textbf{0.358} \\
        \bottomrule
    \end{tabular}
    }
    \caption{Prediction performance at $1\mathrm{s}$, $2\mathrm{s}$, and $4\mathrm{s}$ horizons, averaged over 10 unseen test scenes.}
    \label{tab:main_results}
\end{table*}

The main navigation world model backbone is trained as a conditional flow-matching model~\citep{lipman2022flow}. We use $c_t$ to denote all conditioning information, including the current observation $o_t$ and action $a_t$. Let $\mathcal{E}$ denote the frozen VAE encoder and $z_{t+1}=\mathcal{E}(o_{t+1})$ the latent representation of the target observation. Given Gaussian noise $\epsilon \sim \mathcal{N}(0,I)$ and a flow time $\tau \sim \mathcal{U}(0,1)$, we construct the linear probability path
\begin{equation}
    z_{t+1}^{\tau} = (1-\tau)\epsilon + \tau z_{t+1}.
\end{equation}
Conditioned on $c_t$, the main backbone $f_{\theta}$ predicts the velocity field along this path:
\begin{equation}
    v_{\theta}^{\tau}
    = f_{\theta}\!\left(z_{t+1}^{\tau}, \tau, c_t\right).
    \label{eq:nwm_velocity}
\end{equation}
Its parameters $\theta$ are optimized using the flow-matching prediction loss
\begin{equation}
    \mathcal{L}_{\mathrm{pred}}
    =
    \left\|
    v_{\theta}^{\tau}
    - \left(z_{t+1}-\epsilon\right)
    \right\|_2^2.
    \label{eq:flow_matching_loss}
\end{equation}
At inference time, integrating the learned velocity field transports a noise latent toward the predicted future-observation latent.

During the prediction of $v_{\theta}^{\tau}$ for the future observation $o_{t+1}$, we denote the feature produced by the selected intermediate block $k$ as $h_{t+1}^{k,\tau}$, where $\tau$ denotes the flow time. We attach a shared two-layer MLP pose probe $P_{\phi}$ to this feature. The probe estimates the future absolute pose $x_{t+1}$ and includes an auxiliary classification head that predicts the scene index $e$. We place a gradient reversal layer (GRL) \citep{ganin2016domain} between the intermediate feature and the probe:
\begin{equation}
    \tilde{h}_{t+1}^{k,\tau}
    =
    \operatorname{GRL}_{\lambda}(h_{t+1}^{k,\tau}).
    \label{eq:grl_forward}
\end{equation}

The GRL acts as the identity mapping in the forward pass,
\begin{equation}
    \operatorname{GRL}_{\lambda}(h)
    =
    h,
\end{equation}
but reverses the gradient during backpropagation:
\begin{equation}
    \frac{\partial \operatorname{GRL}_{\lambda}(h)}
    {\partial h}
    =
    -\lambda I,
    \label{eq:grl_operator}
\end{equation}
where $\lambda>0$ controls the strength of the adversarial gradient applied to the backbone. The pose probe predicts both the absolute pose and the scene index from the reversed feature:
\begin{equation}
    \hat{x}_{t+1}, \hat{e}
    =
    P_{\phi}(\tilde{h}_{t+1}^{k,\tau}),
\end{equation}
and is supervised using a pose regression loss
\begin{equation}
    \mathcal{L}_{\mathrm{pose}}
    =
    \left\|
    \hat{x}_{t+1}-x_{t+1}
    \right\|_2^2.
    \label{eq:pose_loss}
\end{equation}
and a scene classification loss
\begin{equation}
    \mathcal{L}_{\mathrm{env}}
    =
    \operatorname{CE}(\hat{e}, e),
    \label{eq:env_loss}
\end{equation}
where $\operatorname{CE}$ denotes the cross-entropy loss.
The total adversarial pose-probe loss is
\begin{equation}
    \mathcal{L}_{\mathrm{adv}}
    =
    \beta_{\mathrm{pose}}\mathcal{L}_{\mathrm{pose}}
    +
    \beta_{\mathrm{env}}\mathcal{L}_{\mathrm{env}}.
    \label{eq:adv_probe_loss}
\end{equation}
where $\beta_{\mathrm{pose}}$ and $\beta_{\mathrm{env}}$ are the respective loss weights.

Following the standard domain-adversarial formulation~\citep{ganin2016domain}, DS-NWM is optimized using the combined loss
\begin{equation}
    \mathcal{L}_{\mathrm{DS\text{-}NWM}}
    =
    \mathcal{L}_{\mathrm{pred}}
    +
    \mathcal{L}_{\mathrm{adv}}.
    \label{eq:dsnwm_loss}
\end{equation}
Because the GRL scales and reverses the pose-probe gradients only for the backbone, the two parameter sets follow distinct optimization objectives:
\begin{align}
    \theta^{*}
    &=
    \arg\min_{\theta}
    \left[
    \mathcal{L}_{\mathrm{pred}}(\theta)
    -
    \lambda\mathcal{L}_{\mathrm{adv}}(\theta,\phi)
    \right],
    \notag\\
    \phi^{*}
    &=
    \arg\min_{\phi}
    \mathcal{L}_{\mathrm{adv}}(\theta,\phi).
    \label{eq:dsnwm_adversarial_objectives}
\end{align}
The reversed gradients penalize the backbone for exposing scene identity and absolute position to this probe. The prediction loss continues to supervise the same backbone.

\begin{figure*}[t]
    \centering
    \includegraphics[width=0.8\linewidth]{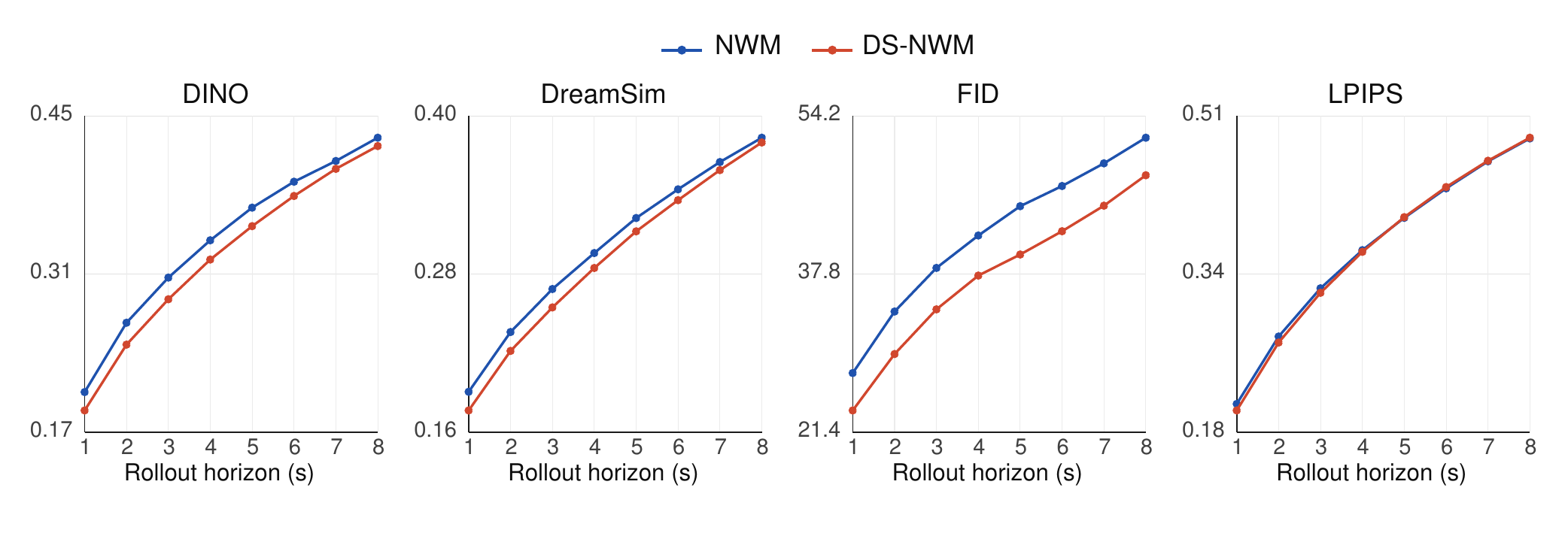}
    \caption{Autoregressive rollout metrics on unseen test scenes. Starting from the initial observation, each generated frame is recursively fed back to predict the next frame at 1 FPS.}
    \label{fig:rollout_metric_curves}
\end{figure*}

\begin{figure*}[t]
    \centering
    \includegraphics[width=0.9\textwidth]{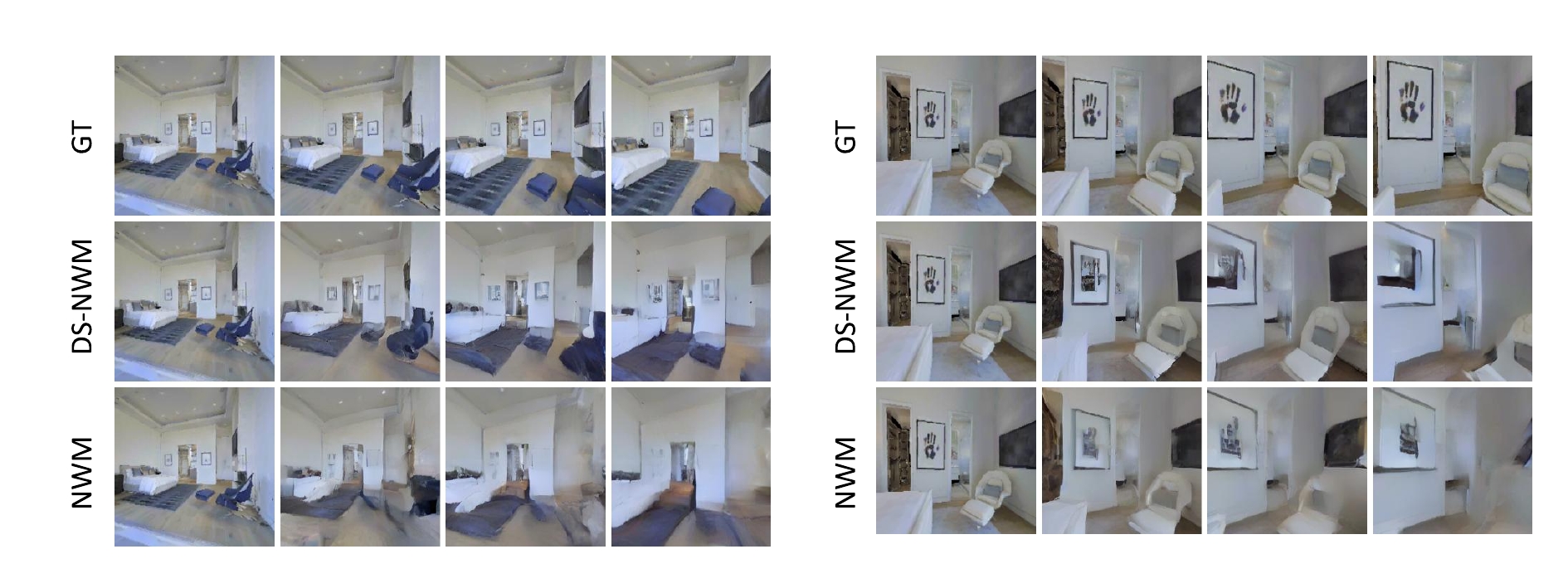}
    \caption{Qualitative autoregressive rollouts in two unseen scenes. Each sequence compares ground truth (GT), DS-NWM, and NWM over successive predicted frames.}
    \label{fig:qualitative_rollouts}
\end{figure*}

\section{Experiments}

\subsection{Experimental Setup}

We evaluate navigation-world-model prediction in Habitat~\citep{savva2019habitat} using Matterport3D (MP3D) indoor scenes~\citep{chang2017matterport3d}, with a fixed split of 20 training scenes and 10 unseen test scenes. For each training scene, we collect 200 action-conditioned trajectories.

Both the NWM baseline and DS-NWM use the NWM-B architecture from Navigation World Models~\citep{bar2025navigation}, which employs a conditional diffusion transformer (CDiT) backbone with 12 DiT blocks and contains about 190M parameters. DS-NWM retains the same predictive architecture and adds adversarial pose-probe supervision to an intermediate feature. All pose probes in our experiments are two-layer MLPs with an absolute-pose regression head and an auxiliary scene-index classification head. We train all models for 400k steps using AdamW with a learning rate of $8\times10^{-5}$ on one NVIDIA A100 GPU. By default, the pose probe is attached after block~4. We evaluate prediction quality using cosine distance between DINO ViT-S/16 [CLS] embeddings~\citep{caron2021emerging}, DreamSim~\citep{fu2023dreamsim}, FID~\citep{heusel2017gans}, and LPIPS~\citep{zhang2018unreasonable}. Unless otherwise stated, all tables report direct single-step predictions of the future observation at the specified horizon and intermediate observations are not recursively generated.

\subsection{Unseen-Scene Prediction}

We first evaluate whether adversarial pose supervision improves direct prediction in unseen environments. Table~\ref{tab:main_results} reports single-step predictions of observations $1\mathrm{s}$, $2\mathrm{s}$, and $4\mathrm{s}$ into the future. Each future observation is predicted directly from the current observation and the relative action leading to the target pose, without autoregressively generating intermediate observations. DS-NWM outperforms NWM across every metric and horizon.

We additionally evaluate autoregressive rollouts, where each generated observation is fed back into the model to predict the next frame. Unlike the direct single-step predictions reported in the tables, such an evaluation exposes the model to its own previous predictions and therefore measures error accumulation over time. Figure~\ref{fig:rollout_metric_curves} shows that DS-NWM achieves lower FID throughout the rollout. The qualitative examples in Figure~\ref{fig:qualitative_rollouts} show a consistent result: DS-NWM produces predictions with greater structural consistency in scene geometry and object layout as the rollout progresses, whereas NWM accumulates stronger distortions and blur.
\begin{figure*}[!t]
    \centering
    \includegraphics[width=0.92\textwidth]{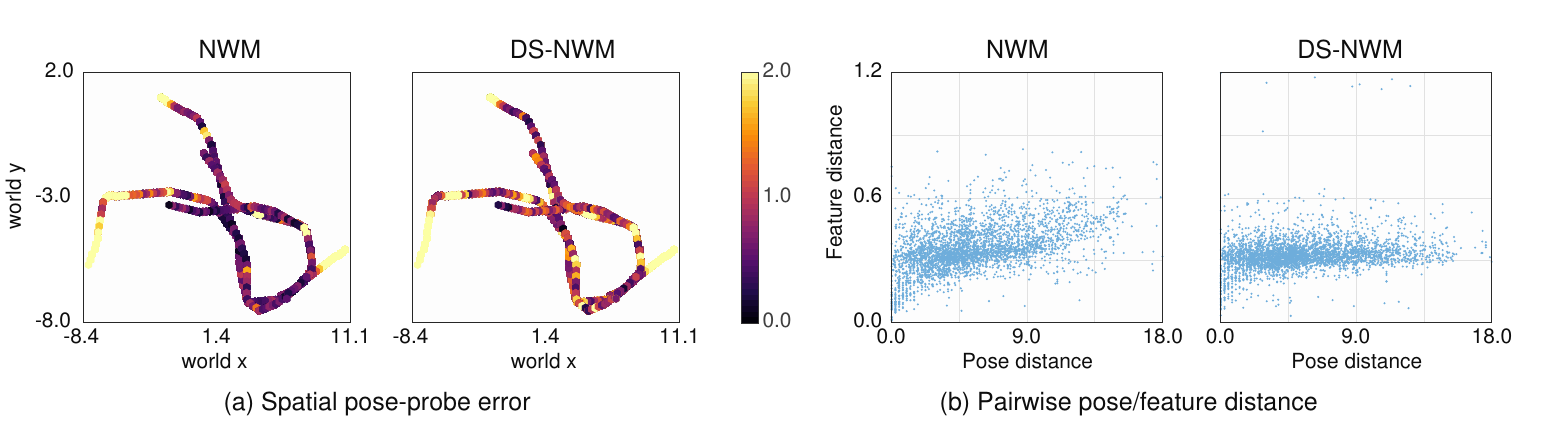}
    \caption{Spatial-memory analysis from the same probe experiment. (a) Pose-prediction errors at ground-truth agent locations in top-down map coordinates (world $x/y$). (b) True spatial distance versus intermediate-feature distance for sampled observation pairs.}
    \label{fig:pose_probe_spatial_pairwise}
\end{figure*}

\begin{figure}[!t]
    \centering
    \includegraphics[width=0.85\linewidth]{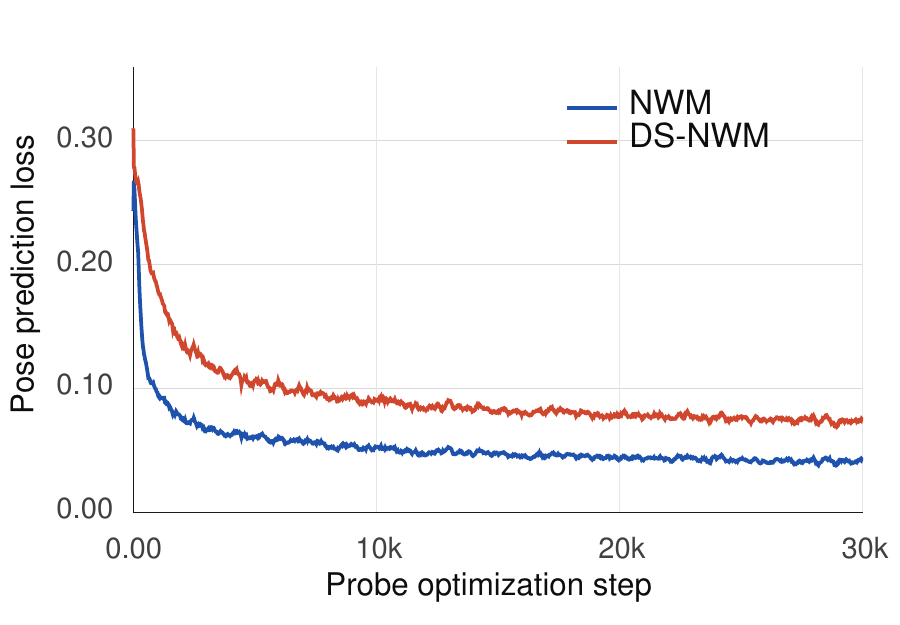}
    \caption{Pose-probe training-loss curves on frozen block-4 features from NWM and DS-NWM using the same two-layer MLP probe and Habitat training data.}
    \label{fig:pose_probe_diag_loss}
\end{figure}
We also evaluate image-goal navigation by pairing each world model with a CEM planner. Across the same 10 unseen test scenes, with 10 episodes per scene (100 per model), navigation success rises from 43\% with NWM to 55\% with DS-NWM, a gain of 12 percentage points.

\subsection{Spatial-Memory Analysis}
\label{sec:pose_probe}

We further analyze how adversarial training affects the accessibility of absolute position in intermediate features. We freeze the block-4 features of the standard NWM and DS-NWM, and train the same two-layer MLP pose probe on the same Habitat training scene. In both cases, the probe predicts the future absolute pose $x_{t+1}$, so differences in pose error reflect the information exposed by the frozen features rather than differences in probe capacity or supervision.

Figure~\ref{fig:pose_probe_diag_loss} shows that the same probe converges more slowly and reaches a higher loss on frozen DS-NWM features. Its position errors are also larger across the scene (Figure~\ref{fig:pose_probe_spatial_pairwise}a). For pairs of observations, feature distance increases with physical distance more clearly in NWM than in DS-NWM (Figure~\ref{fig:pose_probe_spatial_pairwise}b). Together, these results show weaker spatial organization by absolute position and reduced position accessibility to the tested probe.

\subsection{Ablation on Adversarial Supervision Depth}

We vary the GRL insertion block to identify where adversarial pose supervision is most effective. As shown in Table~\ref{tab:ablation_depth}, block~4 achieves the best overall performance, and performance generally degrades beyond block~4, with block~10 performing worst on most metrics. We therefore use block~4 for the remaining experiments.

\begin{table}[t]
    \centering
    {
    \small
    \setlength{\tabcolsep}{3.5pt}
    \begin{tabular}{lcccc}
        \toprule
          & DINO & DreamSim & FID & LPIPS \\
        \midrule
        Block 2  & 0.255 & 0.229 & 33.94 & \textbf{0.273} \\
        Block 4  & \textbf{0.252} & \textbf{0.226} & \textbf{33.15} & 0.274 \\
        Block 6  & 0.255 & 0.229 & 33.74 & 0.275 \\
        Block 8  & 0.257 & 0.232 & 34.63 & 0.276 \\
        Block 10 & 0.260 & 0.233 & 35.28 & 0.276 \\
        \bottomrule
    \end{tabular}
    }
    \caption{Ablation on GRL insertion depth. Each entry averages the corresponding metric over the 1, 2, and 4 second prediction horizons.}
    \label{tab:ablation_depth}
\end{table}

\begin{figure}[t]
    \centering
    \includegraphics[width=\linewidth]{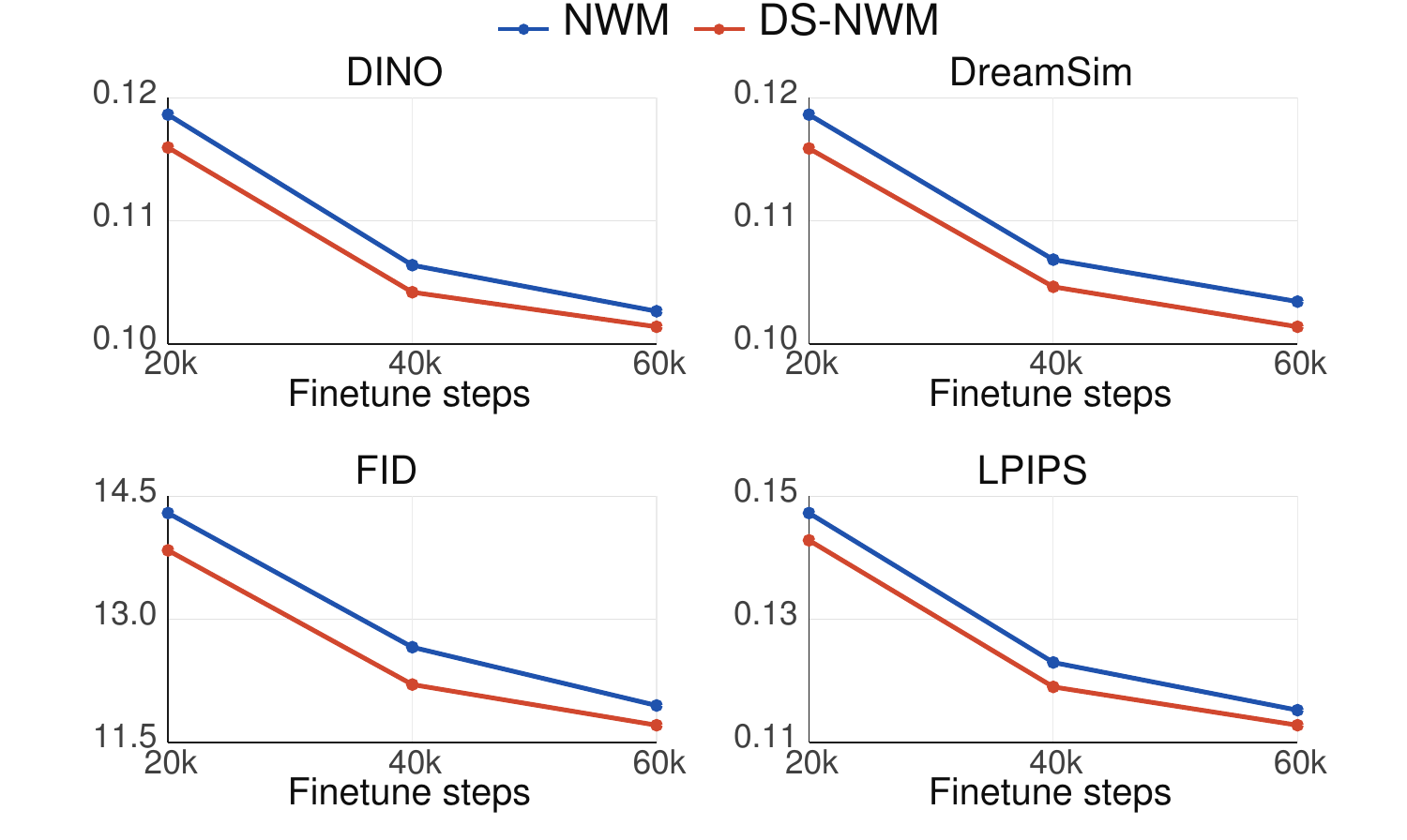}
    \caption{Prediction metrics averaged across five held-out scenes at each checkpoint after finetuning separately on each scene.}
    \label{fig:finetune_step_curves}
\end{figure}

\begin{figure*}[t]
    \centering
    \includegraphics[width=0.9\linewidth]{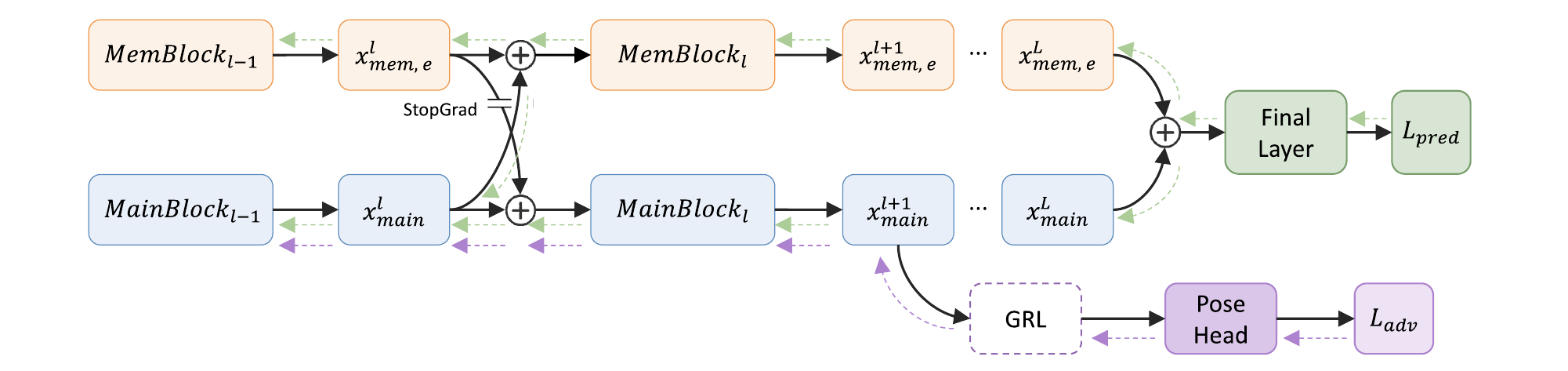}
    \caption{DS-NWM-Mem extension for seen-scene prediction. Scene-specific MemBlocks provide explicit memory to the prediction stream, while adversarial pose supervision remains attached to the shared main branch.}
    \label{fig:dsnwm_mem}
\end{figure*}

\begin{table*}[t]
    \centering
    {
    \small
    \setlength{\tabcolsep}{2.5pt}
    \begin{tabular}{@{}l*{12}{c}@{}}
        \toprule
        Method & \multicolumn{3}{c}{DINO $\downarrow$} & \multicolumn{3}{c}{DreamSim $\downarrow$} & \multicolumn{3}{c}{FID $\downarrow$} & \multicolumn{3}{c}{LPIPS $\downarrow$} \\
        \cmidrule(lr){2-4} \cmidrule(lr){5-7} \cmidrule(lr){8-10} \cmidrule(lr){11-13}
         & 1s & 2s & 4s & 1s & 2s & 4s & 1s & 2s & 4s & 1s & 2s & 4s \\
        \midrule
        NWM & 0.185 & 0.195 & 0.214 & 0.172 & 0.182 & 0.197 & 36.62 & 38.22 & 40.28 & 0.212 & 0.236 & 0.267 \\
        DS-NWM & 0.185 & 0.191 & 0.207 & 0.175 & 0.179 & 0.192 & 36.53 & 36.80 & 38.45 & 0.215 & 0.234 & 0.263 \\
        NWM-Mem & 0.179 & 0.187 & 0.202 & 0.168 & 0.174 & 0.186 & 35.68 & 36.74 & 37.59 & 0.211 & 0.232 & 0.257 \\
        DS-NWM-Mem w/o StopGrad & 0.184 & 0.201 & 0.217 & 0.174 & 0.186 & 0.200 & 36.79 & 39.04 & 41.58 & 0.224 & 0.255 & 0.289 \\
        DS-NWM-Mem & \textbf{0.176} & \textbf{0.184} & \textbf{0.198} & \textbf{0.165} & \textbf{0.173} & \textbf{0.184} & \textbf{34.06} & \textbf{35.18} & \textbf{36.34} & \textbf{0.210} & \textbf{0.228} & \textbf{0.254} \\
        \bottomrule
    \end{tabular}
    }
    \caption{Prediction performance on seen scenes at $1\mathrm{s}$, $2\mathrm{s}$, and $4\mathrm{s}$ horizons.}
    \label{tab:seen_memory_results}
\end{table*}

\subsection{Finetuning on Unseen Scenes}
\label{sec:finetune}

For each of five held-out scenes, we initialize each model from its pretrained checkpoint and finetune it on that scene's trajectories. Both models use identical optimization schedules and data budgets. At 20k, 40k, and 60k steps, we evaluate each model in its respective scene and average each metric across the five scenes.

Figure~\ref{fig:finetune_step_curves} shows lower DINO distance, DreamSim, FID, and LPIPS for DS-NWM than for NWM at all three plotted steps. The gap is visible at 20k steps and persists through 60k. These results suggest that DS-NWM pretraining benefits prediction when adapting to a new environment.

\subsection{Extension to Seen-Scene Prediction}
\label{sec:seen_memory}

The previous experiments focus on unseen-scene generalization, where scene-specific spatial-memory knowledge can be harmful because it does not transfer to new environments. However, scene-specific spatial-memory knowledge itself is not inherently undesirable: in seen scenes, it can provide useful knowledge about stable layouts and object locations. We therefore extend DS-NWM with a decoupled memory branch that stores scene-specific spatial-memory knowledge outside the shared predictive backbone.

We introduce \textbf{DS-NWM-Mem}, an extension that adds a scene-specific memory block to each transformer layer, as illustrated in Figure~\ref{fig:dsnwm_mem}. The memory branch adds about 8M parameters for each scene. For scene $e$, let $x_{\mathrm{main}}^\ell$ denote the shared hidden state and $x_{\mathrm{mem},e}^\ell$ denote the scene-specific memory state at layer $\ell$. Using the same conditioning variable $c_t$ defined for the main world model, the layer update is
\begin{align}
    x_{\mathrm{main}}^{\ell+1}
    &= \operatorname{MainBlock}_{\ell}\!\left(
    x_{\mathrm{main}}^{\ell}
    + \operatorname{StopGrad}\!\left(x_{\mathrm{mem},e}^{\ell}\right),
    c_t
    \right), \notag\\
    x_{\mathrm{mem},e}^{\ell+1}
    &= \operatorname{MemBlock}_{\ell,e}\!\left(
    x_{\mathrm{main}}^{\ell} + x_{\mathrm{mem},e}^{\ell}
    \right).
    \label{eq:dsnwm_mem_update}
\end{align}
Here, the stop-gradient operation prevents adversarial gradients from flowing from the shared main branch into the scene-specific memory branch.
The final prediction head operates on the fused representation $x_{\mathrm{main}}^{L}+x_{\mathrm{mem},e}^{L}$, while the adversarial pose probe remains attached to the shared main branch. In this design, the MemBlocks learn scene-specific spatial-memory knowledge for each environment, whereas the MainBlocks learn transferable predictive knowledge from all training data.

To ensure a fair comparison, we include two additional variants. \textbf{NWM-Mem} adds the same scene-specific MemBlocks to the NWM baseline without adversarial pose supervision, testing whether the improvement comes merely from the increased number of parameters. \textbf{DS-NWM-Mem w/o StopGrad} removes the stop-gradient operation, allowing adversarial gradients to reach the memory branch and testing whether the explicit separation between memory and shared prediction is necessary.

Table~\ref{tab:seen_memory_results} reports seen-scene prediction results. Adding memory improves the NWM baseline, showing that scene-specific information is useful when test scenes are observed during training. Since NWM-Mem adds the same scene-specific memory branch, its weaker performance compared with DS-NWM-Mem indicates that the improvement is not merely due to the increased number of parameters. Removing StopGrad hurts performance, suggesting that adversarial gradients should be kept out of the memory branch. These results support the intended separation between a transferable shared branch and a scene-specific memory branch.

\section{Conclusion}

We study spatial memory in navigation world models and show that it can act as a shortcut that weakens unseen-scene generalization. DS-NWM reduces this shortcut by using adversarial pose supervision to decouple scene-specific spatial-memory knowledge from transferable predictive knowledge in the shared backbone, leading to better unseen-scene prediction and more effective finetuning. We also extend this idea to seen-scene prediction with DS-NWM-Mem, which stores useful scene-specific spatial-memory knowledge in separate MemBlocks while keeping the MainBlocks focused on transferable predictive knowledge. Future work can explore more adaptive memory allocation and study how memory decoupling supports continual learning across changing environments.

\section*{Acknowledgments}
This work is supported in part by Brain Science and Brain-like Intelligence Technology-National Science and Technology Major Project (Grant No.~2026ZD0221902), in part by Beijing Natural Science Foundation (Grant No.~L252095), and the opening project from the State Key Laboratory of Autonomous Intelligent Unmanned Systems (No.~ZZKF2025ZD-2-2).

\bibliography{aaai2027}

\clearpage
\twocolumn[\centering\Large\bfseries Supplementary Material\par\vspace{1em}]
This document provides supplementary material for the main paper.

\section{Training Details}

\subsection{Hyperparameter Summary}

The training hyperparameters are summarized in Table~\ref{tab:supp_training_details}. The context size specifies how many historical images are used as conditioning information; these historical observations are injected into the prediction backbone through cross-attention.

\begin{table}[!ht]
    \centering
    {
    \small
    \setlength{\tabcolsep}{2.4pt}
    \begin{tabular}{@{}>{\raggedright\arraybackslash}p{0.36\linewidth}c>{\raggedright\arraybackslash}p{0.434\linewidth}@{}}
        \toprule
        Hyperparameter & Value & Description \\
        \midrule
        Batch size & 32 & Number of samples per optimization step \\
        Learning rate & $8\times10^{-5}$ & AdamW learning rate \\
        Image size & $224\times224$ & Input observation resolution \\
        Context size & 4 & Four observations are used as temporal context \\
        FM training timesteps & 50 & Number of flow-matching timesteps during training \\
        FM inference steps & 10 & Number of integration steps during generation \\
        GRL warm-up & 50\% & GRL coefficient is zero for the first half of training \\
        GRL ramp & $x^2$ & Quadratic increase after warm-up \\
        Maximum GRL coefficient $\lambda$ & 0.1 & Final gradient-reversal strength \\
        Pose loss weight $\beta_{\mathrm{pose}}$ & 0.1 & Weight for absolute-pose regression \\
        Env loss weight $\beta_{\mathrm{env}}$ & 0.1 & Weight for scene-identity classification \\
        \bottomrule
    \end{tabular}
    }
    \caption{Training and inference hyperparameters.}
    \label{tab:supp_training_details}
\end{table}

\newpage
\subsection{GRL Warm-Up Schedule}

For adversarial pose-probe supervision, we use a delayed warm-up for the GRL coefficient. During the first 50\% of training, the coefficient is set to zero, so the backbone first learns the basic action-conditioned prediction task without adversarial pressure. After this warm-up period, the coefficient increases quadratically as $x^2$ until it reaches 0.1, where $x$ is the normalized progress over the second half of training. This schedule introduces the pose-regression signal and auxiliary scene-classification signal gradually and avoids destabilizing early flow-matching training.

\subsection{Pose Probe Implementation}

The pose probe uses shared MLP layers before branching into two prediction heads. The pose head is a linear layer with shape $(\mathrm{hidden\_dim}, 2)$ and regresses the 2D absolute pose, while the auxiliary environment head is a linear layer with shape $(\mathrm{hidden\_dim}, \mathrm{num\_scenes})$ and predicts the scene identity. For the pose regression target, we center the ground-truth coordinates separately for each scene by subtracting the scene center coordinate, but do not apply scale normalization.

\section{Evaluation Protocol}

In our dataset, the robot moves at $0.25\mathrm{m/s}$ with an angular velocity of $15^\circ/\mathrm{s}$. The $1\mathrm{s}$, $2\mathrm{s}$, and $4\mathrm{s}$ results in the main paper tables use direct prediction: the model is conditioned on the ground-truth current observation and directly predicts the target image after the specified time interval, without feeding intermediate generated observations back into the model. In contrast, the rollout setting evaluates recursive generation. The model first predicts the $1\mathrm{s}$ future observation, then uses this generated observation as input to predict the $2\mathrm{s}$ observation, and continues autoregressively for later steps. The rollout curves and Table~\ref{tab:supp_rollout_full} report this 1 FPS autoregressive setting.

\onecolumn
\section{Seen-Scene Memory Details}

\begin{figure}[!ht]
    \centering
    \includegraphics[width=0.82\linewidth]{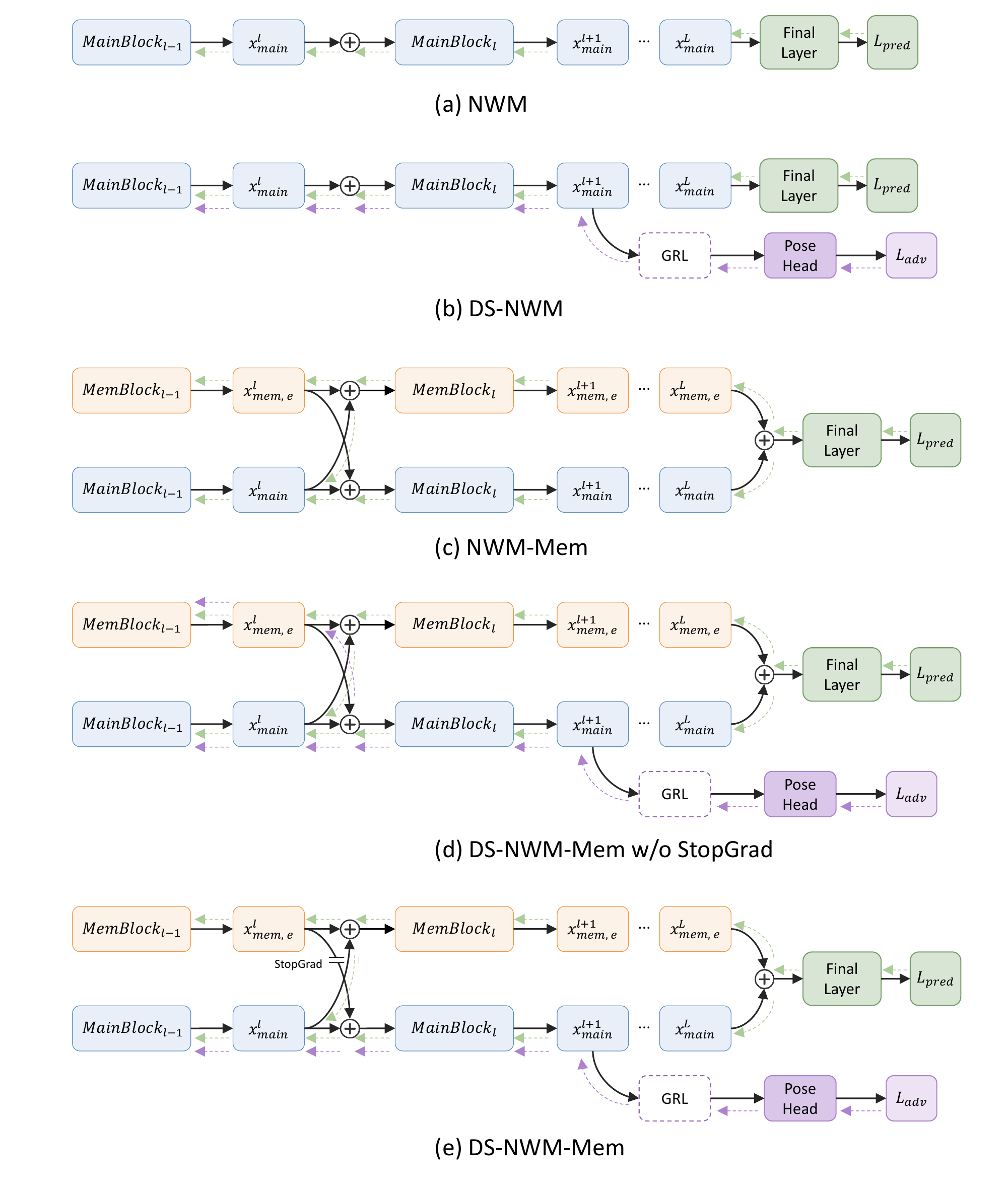}
    \caption{Supplementary illustration of the seen-scene memory variants, including NWM, DS-NWM, NWM-Mem, DS-NWM-Mem, and DS-NWM-Mem w/o StopGrad.}
    \label{fig:supp_mem_variants}
\end{figure}

For seen-scene prediction, \textbf{NWM-Mem} adds scene-specific MemBlocks to the NWM baseline to test whether explicit memory alone improves prediction. \textbf{DS-NWM-Mem w/o StopGrad} combines the DS-NWM main branch with scene-specific MemBlocks but allows adversarial gradients to reach the memory branch. \textbf{DS-NWM-Mem} further applies StopGrad when fusing memory features into the prediction stream, allowing the MemBlocks to preserve scene-specific spatial-memory knowledge while the MainBlocks learn transferable predictive knowledge. The structural comparison among these memory variants is shown in Figure~\ref{fig:supp_mem_variants}.

\clearpage
\raggedbottom
\section{Additional Raw Results}

This section provides raw numerical results for experiments that are summarized as curves or averaged tables in the main paper.

The main paper visualizes autoregressive rollout performance in the rollout metric curve figure. Table~\ref{tab:supp_rollout_full} provides the corresponding raw metric values at each 1 FPS rollout step. All metrics are lower-is-better.

\begin{table}[!ht]
    \centering
    {
    \small
    \setlength{\tabcolsep}{6pt}
    \begin{tabular}{@{}ll*{8}{c}@{}}
        \toprule
        Metric & Method & Step 0 & Step 1 & Step 2 & Step 3 & Step 4 & Step 5 & Step 6 & Step 7 \\
        \midrule
        DINO & NWM & 0.205 & 0.266 & 0.305 & 0.338 & 0.367 & 0.390 & 0.408 & 0.428 \\
        DINO & DS-NWM & \textbf{0.189} & \textbf{0.247} & \textbf{0.286} & \textbf{0.321} & \textbf{0.351} & \textbf{0.377} & \textbf{0.401} & \textbf{0.421} \\
        \midrule
        DreamSim & NWM & 0.190 & 0.235 & 0.268 & 0.295 & 0.321 & 0.343 & 0.364 & 0.382 \\
        DreamSim & DS-NWM & \textbf{0.175} & \textbf{0.221} & \textbf{0.254} & \textbf{0.283} & \textbf{0.311} & \textbf{0.335} & \textbf{0.358} & \textbf{0.379} \\
        \midrule
        FID & NWM & 27.53 & 33.90 & 38.41 & 41.77 & 44.81 & 46.90 & 49.25 & 51.90 \\
        FID & DS-NWM & \textbf{23.65} & \textbf{29.50} & \textbf{34.12} & \textbf{37.62} & \textbf{39.80} & \textbf{42.22} & \textbf{44.86} & \textbf{48.01} \\
        \midrule
        LPIPS & NWM & 0.205 & 0.276 & 0.327 & 0.367 & \textbf{0.401} & \textbf{0.432} & \textbf{0.461} & \textbf{0.485} \\
        LPIPS & DS-NWM & \textbf{0.199} & \textbf{0.270} & \textbf{0.322} & \textbf{0.366} & 0.402 & 0.434 & 0.462 & 0.486 \\
        \bottomrule
    \end{tabular}
    }
    \caption{Raw autoregressive rollout metrics on unseen test scenes. Each generated frame is recursively fed back into the model to predict the next frame at 1 FPS. Lower is better.}
    \label{tab:supp_rollout_full}
\end{table}

The main paper reports the average result of the adversarial-supervision depth ablation across the $1\mathrm{s}$, $2\mathrm{s}$, and $4\mathrm{s}$ prediction horizons. Table~\ref{tab:supp_ablation_depth_full} provides the corresponding per-horizon results. All metrics are lower-is-better. The block-4 configuration achieves the best overall trade-off across horizons and is therefore used as the default DS-NWM setting in the main experiments.

\begin{table}[!ht]
    \centering
    {
    \small
    \setlength{\tabcolsep}{5pt}
    \begin{tabular}{@{}l*{12}{c}@{}}
        \toprule
        Variant & \multicolumn{3}{c}{DINO $\downarrow$} & \multicolumn{3}{c}{DreamSim $\downarrow$} & \multicolumn{3}{c}{FID $\downarrow$} & \multicolumn{3}{c}{LPIPS $\downarrow$} \\
        \cmidrule(lr){2-4} \cmidrule(lr){5-7} \cmidrule(lr){8-10} \cmidrule(lr){11-13}
         & 1s & 2s & 4s & 1s & 2s & 4s & 1s & 2s & 4s & 1s & 2s & 4s \\
        \midrule
        Block 2  & 0.191 & 0.249 & 0.326 & 0.177 & 0.222 & 0.288 & 24.03 & 33.19 & 44.61 & 0.199 & \textbf{0.265} & \textbf{0.356} \\
        Block 4  & \textbf{0.188} & \textbf{0.245} & \textbf{0.322} & \textbf{0.175} & \textbf{0.220} & \textbf{0.284} & \textbf{23.51} & \textbf{31.96} & \textbf{43.99} & \textbf{0.198} & 0.266 & 0.358 \\
        Block 6  & 0.189 & 0.247 & 0.330 & 0.176 & 0.221 & 0.289 & 24.34 & 32.77 & 44.12 & 0.198 & 0.267 & 0.360 \\
        Block 8  & 0.190 & 0.250 & 0.331 & 0.177 & 0.225 & 0.294 & 24.64 & 32.72 & 46.54 & 0.200 & 0.268 & 0.361 \\
        Block 10 & 0.193 & 0.252 & 0.336 & 0.180 & 0.225 & 0.295 & 25.13 & 33.44 & 47.26 & 0.199 & 0.267 & 0.363 \\
        \bottomrule
    \end{tabular}
    }
    \caption{Detailed per-horizon results for the GRL insertion-depth ablation. The main paper reports the average of the $1\mathrm{s}$, $2\mathrm{s}$, and $4\mathrm{s}$ columns for each metric. Lower is better.}
    \label{tab:supp_ablation_depth_full}
\end{table}

\clearpage
\section{Additional Controls for Unseen-Scene Prediction}

\subsection{Regularization Baseline}

We train an NWM baseline with dropout probability 0.1 and weight decay 0.01. We evaluate all three models with the same direct prediction protocol on the 10 unseen test scenes. Regularization yields no consistent improvement over NWM across metrics and prediction horizons (Table~\ref{tab:supp_regularization}).

\begin{table}[!ht]
    \centering
    \small
    \setlength{\tabcolsep}{8pt}
    \begin{tabular}[t]{@{}llrrr@{}}
        \toprule
        Metric & Horizon & NWM & NWM + reg. & DS-NWM \\
        \midrule
        DINO & 1s & 0.205 & 0.203 & \textbf{0.188} \\
         & 2s & 0.262 & 0.266 & \textbf{0.245} \\
         & 4s & 0.338 & 0.337 & \textbf{0.322} \\
        \midrule
        DreamSim & 1s & 0.188 & 0.183 & \textbf{0.175} \\
         & 2s & 0.232 & 0.235 & \textbf{0.220} \\
         & 4s & 0.297 & 0.301 & \textbf{0.284} \\
        \midrule
        FID & 1s & 27.06 & 27.82 & \textbf{23.51} \\
         & 2s & 35.54 & 36.11 & \textbf{31.96} \\
         & 4s & 48.34 & 49.05 & \textbf{43.99} \\
        \midrule
        LPIPS & 1s & 0.206 & 0.204 & \textbf{0.198} \\
         & 2s & 0.270 & 0.269 & \textbf{0.266} \\
         & 4s & 0.361 & 0.362 & \textbf{0.358} \\
        \bottomrule
    \end{tabular}
    \caption{Direct prediction on unseen scenes. NWM + reg. uses dropout (0.1) and weight decay (0.01). Lower is better for all metrics.}
    \label{tab:supp_regularization}
\end{table}

\subsection{Adversarial Loss Ablation}

We remove each probe loss in turn to measure its contribution to unseen-scene prediction (Table~\ref{tab:supp_loss_ablation}). Removing either loss increases FID at every horizon. The increase is larger when we remove absolute-position regression: at 4 seconds, FID rises from 43.99 to 47.19, compared with 45.01 when we remove scene classification.

\begin{table}[!ht]
    \centering
    \small
    \begin{tabular}[t]{@{}lrrr@{}}
        \toprule
        DS-NWM variant & \multicolumn{3}{c}{FID $\downarrow$} \\
        \cmidrule(lr){2-4}
         & 1s & 2s & 4s \\
        \midrule
        w/o pose regression & 26.47 & 34.47 & 47.19 \\
        w/o scene classification & 24.69 & 32.68 & 45.01 \\
        Full model & \textbf{23.51} & \textbf{31.96} & \textbf{43.99} \\
        \bottomrule
    \end{tabular}
    \caption{Effect of the two adversarial losses on direct prediction in unseen scenes.}
    \label{tab:supp_loss_ablation}
\end{table}

\end{document}